\documentclass[10pt,twocolumn,letterpaper]{article}

\usepackage{wacv}              % To produce the CAMERA-READY version
\usepackage{amsmath,amssymb,amsfonts}
\usepackage{graphicx}
\usepackage{booktabs}
\usepackage{multirow}
\usepackage[table]{xcolor}
\usepackage{pifont}
\usepackage{caption}

\definecolor{lightgrayrow}{gray}{0.92}

\definecolor{revblue}{RGB}{0,80,180}
\newcommand{\REMOVE}[1]{}
\newcommand{\ADD}[1]{{\color{revblue}#1}}

\usepackage{verbatim}
\usepackage{multirow}
\usepackage{graphicx}
\usepackage{amsmath} 
\usepackage{amssymb}
\usepackage{float}
\usepackage{color, soul}
\usepackage{enumitem}
\usepackage{subcaption}
\usepackage{mathptmx} % Times font
\usepackage[utf8]{inputenc} % allow utf-8 input
\usepackage[T1]{fontenc} 
\usepackage{booktabs}
\usepackage{graphicx}
\usepackage{flafter}
\usepackage{placeins}
\usepackage{makecell}
\usepackage{cuted} 
\usepackage[dvipsnames]{xcolor}

\usepackage{tabularx}
\usepackage{array}
\usepackage[most]{tcolorbox}
\usepackage{pifont}
\usepackage{fontawesome5}
\renewcommand{\arraystretch}{1}
\newcolumntype{Y}{>{\centering\arraybackslash}X} % centered flexible
\newcolumntype{Z}{>{\raggedright\arraybackslash}X} % left aligned flexible
\usepackage{caption} % in preamble

\definecolor{wacvblue}{rgb}{0.21,0.49,0.74}
\usepackage[pagebackref,breaklinks,colorlinks,allcolors=wacvblue]{hyperref}
\usepackage[normalem]{ulem}

\def\wacvPaperID{2246} % *** Enter the WACV Paper ID here
\def\confName{WACV}
\def\confYear{2027}

\renewcommand{\REMOVE}[1]{{\color{black}\sout{#1}}}
\renewcommand{\ADD}[1]{{\color{black}#1}}

\providecommand{\COMMENT}[1]{}

\title{Learning to Route with Fuzzy Radial Sets for Text-Guided Segmentation}
\vspace{-4pt}
\author{
\setlength{\tabcolsep}{12pt}
\begin{tabular}{@{}ccc@{}}
Srishti Kaushik &
Aryan Das &
Koushik Biswas \\
IGNOU, India &
IIT Kanpur, India &
IIIT Delhi, India \\[8pt]
Moloud Abdar &
Arnab Bhattacharya &
Vinay Kumar Verma \\
UQ, Australia & 
IIT Kanpur, India &
IIT Kanpur, India
\end{tabular}
}
\usepackage{stfloats}

\makeatletter
\renewcommand{\maketitlesupplementary}{%
    \clearpage
    \twocolumn[{%
        \begin{center}
            {\LARGE\bfseries Supplementary\par}
            \vspace{1.5em}
        \end{center}
    }]
}
\makeatother

\begin{document}
\maketitle

\begin{abstract}
Segmenting pulmonary infections from chest radiographs is challenging due to the graded and spatially heterogeneous nature of tissue involvement. 
We propose \textbf{\emph{Radial Fuzzy (RaF) Network}}, a multimodal text-guided segmentation method that incorporates fuzzy reasoning to model uncertainty during cross-modal fusion. 
The architecture introduces a Deep State Space Token Mixer that adapts clinical text embeddings to each decoder resolution using stacked selective state space layers, enabling resolution-aware semantic alignment. 
To capture spatially varying infection patterns, we design Fuzzy Radial Routing Attention, which estimates token-level graded regional memberships via learnable radial basis functions and softly routes features between global linear attention and local depthwise convolution. 
These components are integrated within a Multimodal Fuzzy Fusion block to facilitate uncertainty-aware cross-modal interaction throughout decoding. Multiscale visual features are extracted using a self-supervised pretrained ConvNeXt backbone, and spatial resolution is progressively restored through transposed convolution and subpixel rearrangement. 
Extensive experiments on benchmark chest X-ray datasets demonstrate that \emph{RaF Network} consistently outperforms competitive text-guided and deterministic baselines, achieving State-of-the-Art (SoTA) performance across standard segmentation metrics.
\end{abstract}
% \vspace{-2mm}

\vspace{-0.5cm}
\section{Introduction}
\vspace{-2mm}

\begin{figure}[t]
    % \vspace{-2mm}
    \centering
    \includegraphics[width=0.9\linewidth]{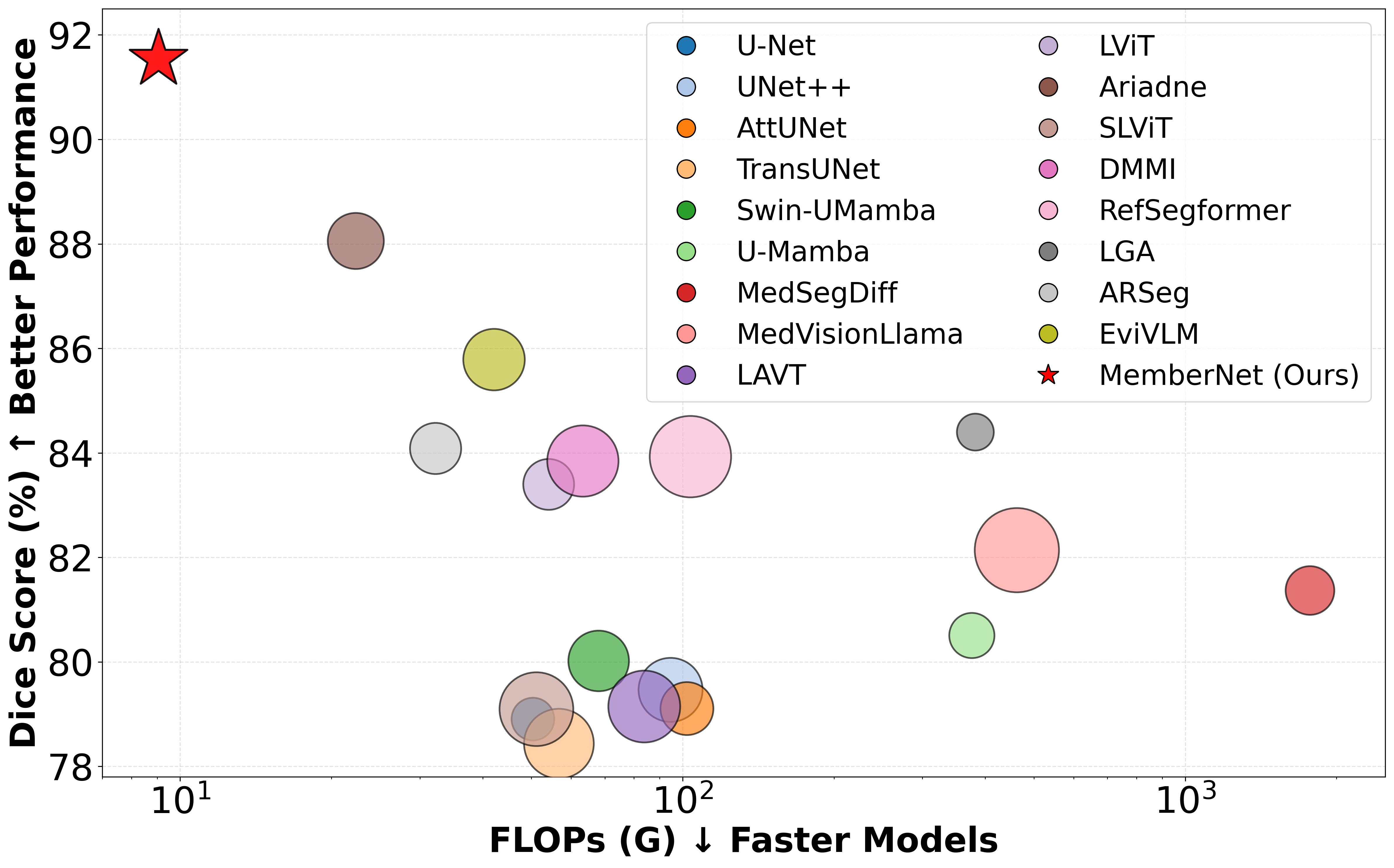}
    \caption{Performance vs.\ Efficiency. RaF Network achieves SoTA Dice score \ADD{at the lowest FLOPs among all compared methods, while keeping parameters lower than most multimodal baselines, where bubble size denotes parameter count.}}
    \vspace{-2mm}
    \label{fig:comp}
\end{figure}

%%%%%%%%%%%%%%%%%%%%%%%%%%%%%%%%%%%%%%%%

% paragraph on clinical need, architectural gap, and core research question
Accurate delineation of infectious lesions in chest radiographs is not only a computational challenge but a clinical necessity with direct implications for patient outcomes. However, a critical gap remains: \textit{existing deep segmentation architectures are not designed to reason under the inherent graded uncertainty of pulmonary pathology}. Pulmonary infections appear as consolidations, ground-glass opacities, and interstitial infiltrates, all of which exhibit diffuse intensity patterns and spatially irregular boundaries. These characteristics lead to gradual transitions between diseased and healthy parenchyma rather than sharp, well-defined contours~\cite{1,2,3}. In contrast, modern deep segmentation models, whether convolutional or transformer-based, operate through deterministic, rigid feature transformations and binary operator selection~\cite{1,2,3}. This rigidity is fundamentally misaligned with the continuous and uncertain nature of pulmonary tissue involvement. In clinical settings, radiologists interpret such findings using probabilistic reasoning and context-dependent judgment. While text-guided segmentation attempts to align visual features with clinical prompts through cross-attention~\cite{16,17}, conventional attention mechanisms rely on fixed weighted aggregation~\cite{2}. This approach suppresses both visual and linguistic ambiguity, limiting the model’s ability to reason effectively under partial evidence and uncertain boundaries. Consequently, this is not merely a minor shortcoming but a fundamental mismatch between the computational design of current architectures and the true presentation of pulmonary disease.

%%%%%%%%%%%%%%%%%%%%%%%%%%%%%%%%%%%%%%%%%
\begin{figure*}[t]
  \vspace{-2mm}
  \centering
  \includegraphics[width=\textwidth]{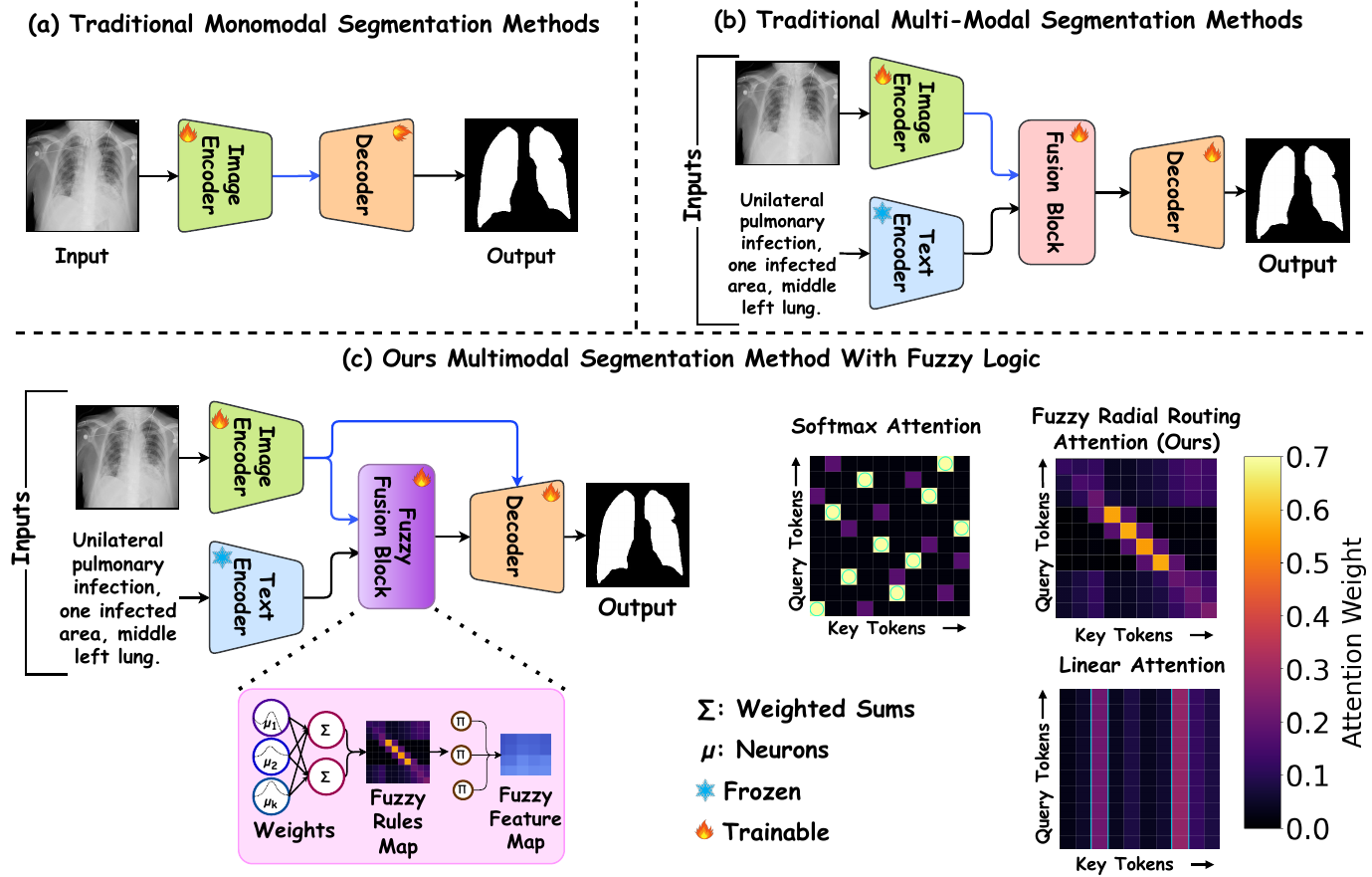} 
  \caption{From conventional to fuzzy multimodal segmentation. 
    (a) Traditional unimodal methods rely solely on image features. 
    (b) Conventional multimodal approaches incorporate text via standard fusion mechanisms but lack adaptive interaction. 
    (c) Our proposed framework introduces fuzzy logic into multimodal fusion, enabling adaptive token routing through Fuzzy Radial Routing Attention, which balances local and global context for improved segmentation.}
  \label{fig:teaser}
  \vspace{-2mm}
\end{figure*}
%%%%%%%%%%%%%%%%%%%%%%%%%%%%%%%%%%%%%%%%%

%%%%%%%%%%%%%%%%%%%%%%%%%%%%%%%%%%%%%%%%%
\vspace{-2mm}
\begin{tcolorbox}[ 
colback=green!8, colframe=green!50!black, 
boxrule=0.8pt, arc=3mm, left=1mm, 
right=1mm, top=1mm, bottom=1mm
]
\centering
\textit{\textbf{{\color{orange!85!yellow}\faLightbulb} 
Can we design a segmentation framework that natively models graded uncertainty throughout multimodal fusion, rather than imposing deterministic rigidity onto an inherently ambiguous problem?
}}
\end{tcolorbox}
\vspace{-2mm}
%%%%%%%%%%%%%%%%%%%%%%%%%%%%%%%%%%%%%%%%%

% why fuzzy logic is the right answer
Fuzzy logic provides a mathematically grounded and computationally tractable framework for exactly this purpose, modeling graded truth, partial membership, and uncertainty-aware inference within learned representations~\cite{EviVLM}. By assigning continuous degrees of membership rather than enforcing binary inclusion, it enables networks to reason across spectra of relevance and modulate computation according to the strength of evidence at each spatial token. This correspondence to clinical reality is direct and principled, as densely consolidated regions benefit from broader contextual reasoning, whereas diffuse and ambiguous boundaries demand heightened local sensitivity. Deterministic architectures apply uniform operators across all spatial regions, blind to this variability. Fuzzy-guided networks, in contrast, adaptively adjust computation through graded memberships, yielding representations that reflect the heterogeneous spatial structure of pulmonary pathology rather than flattening it.

% why the existing solution fails and the gap remains
\textit{Despite this natural and principled correspondence, the community has systematically failed to integrate fuzzy reasoning into deep multimodal segmentation.} Existing text-guided architectures employ fixed cross-attention without any uncertainty modeling~\cite{16,17}; their visual encoders apply spatially uniform transformations irrespective of regional ambiguity; and their decoders generate hard predictions while discarding graded intermediate representations entirely. The consequence is predictable and consistent: \textit{these methods impose crisp, deterministic semantics onto a problem that is fundamentally continuous and uncertain}. This is not a gap that can be closed by tuning hyperparameters or scaling data. It demands a ground-up rethinking of how uncertainty is represented and propagated across the full multimodal fusion pipeline. To the best of our knowledge, no prior work embeds membership-driven fuzzy routing within a multimodal fusion framework specifically designed for clinical image segmentation, a principled and practically significant absence in the literature.

% our solution
\textit{We argue that two problems must be addressed together, and that prior work has resolved neither.} \textbf{First}, effective clinical segmentation demands a fusion architecture capable of modeling graded uncertainty at the token level across both modalities, rather than imposing sharp alignments that suppress ambiguity. \textbf{Second}, \textit{the mismatch between uniform spatial computation and heterogeneous lesion structure represents an equally fundamental bottleneck} that has been largely overlooked, as all spatial tokens are processed identically regardless of whether they belong to dense consolidation regions or diffuse ground-glass boundaries. 

To address these, we introduce \textit{\textbf{RaF Network}}, a fuzzy-integrated multimodal framework for text-guided chest X-ray infection segmentation that directly tackles both issues. Its core component is the \textit{\textbf{Multimodal Fuzzy Fusion (MFF)}} block, a modular unit that enables uncertainty-aware text transformation, fuzzy-guided visual self-refinement, and structured cross-modal alignment within a unified design. Visual features are extracted using a ConvNeXt backbone~\cite{convnext} pretrained with DINOv3 self-supervised learning~\cite{dinov3}, producing multiscale representations that are progressively refined by the MFF block from coarse to fine resolutions across decoder stages. \ADD{The outcome is compelling: as illustrated in Figure~\ref{fig:comp}, RaF Network achieves the highest Dice score among all compared methods while requiring the lowest FLOPs, demonstrating a strong accuracy--efficiency trade-off.} We further highlight in Figure~\ref{fig:teaser} how the proposed framework fundamentally differs from existing SoTA approaches.
Our key contributions are as follows:
\begin{itemize}%[leftmargin=*]
    \item \textbf{\textit{RaF Network}}: A novel fuzzy-based multimodal framework for text-guided chest X-ray infection segmentation that establishes a principled correspondence between the graded nature of pulmonary pathology and the uncertainty-aware computations of the network, surpassing prior text-guided and deterministic models.

    \item \textbf{\textit{Fuzzy Radial Routing Attention (FRRA)}}: A novel token-level attention employing learnable Radial Basis Membership Functions and Rule-based Fuzzy inference to dynamically route each token between global linear attention and local depthwise convolution, allocating resources according to graded regional evidence rather than applying uniform operators across all spatial locations.

    \item \textbf{\textit{Deep State Space Token Mixer (DSTM)}}: A Selective State Space module that transforms and adapts clinical text representations across decoder scales with sub-quadratic complexity, capturing meaningful linguistic dependencies while respecting the varying token sequence lengths demanded at each fusion stage.
\end{itemize}

\section{Related Work}

\begin{figure*}[t]
    \vspace{-3mm}
    \centering
    \includegraphics[width=0.95\textwidth, height=0.45\textwidth]{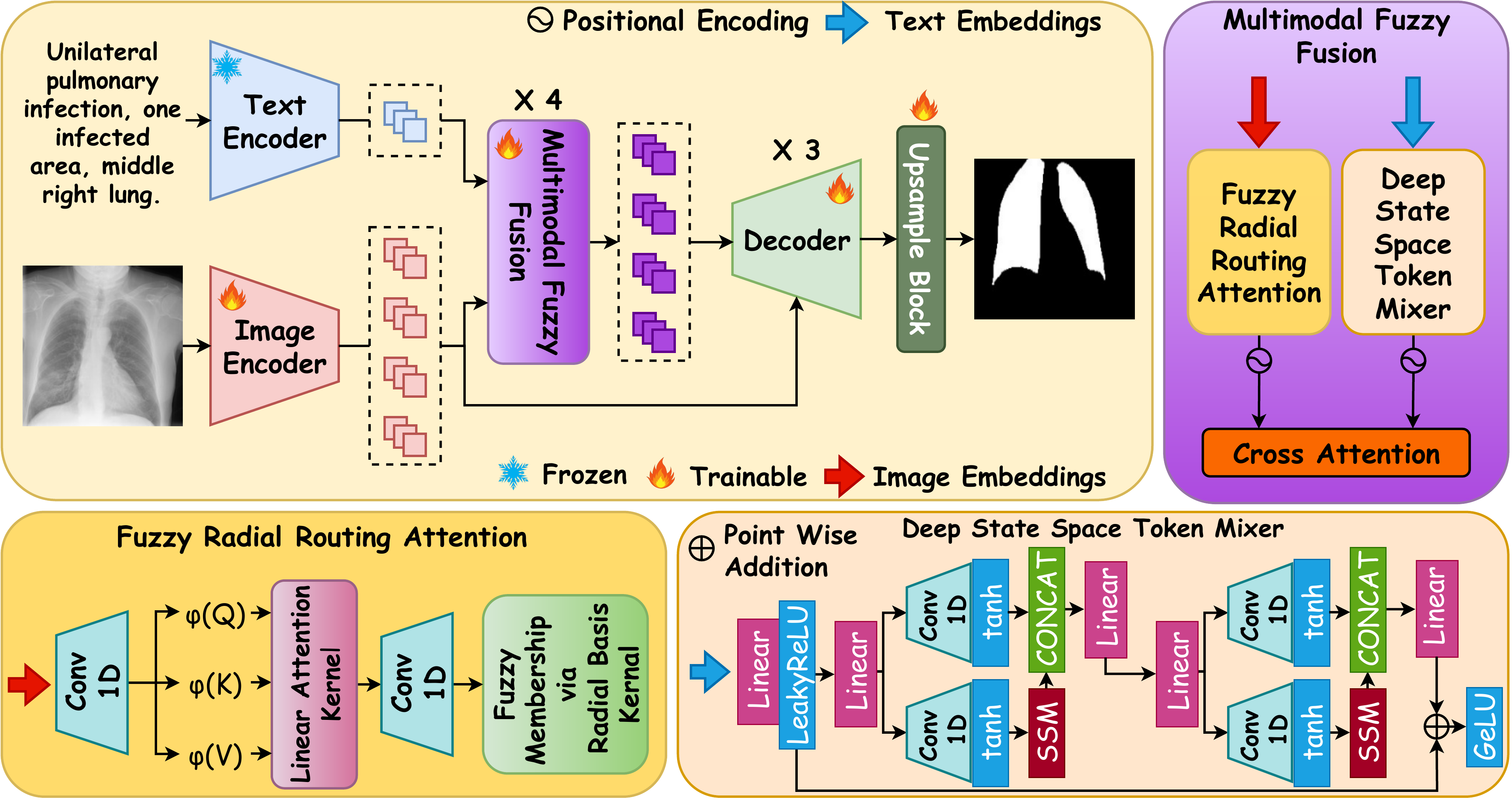}
    \caption{Multimodal Fusion Architecture for Medical Image Segmentation. The framework fuses radiological images and clinical text through parallel encoders and four fusion blocks. Two novel attention mechanisms, Fuzzy Radial Routing Attention and Deep State Space Token Mixer, enable efficient multimodal feature interaction via cross-attention for final segmentation.}
    \label{fig:mff_architecture}
    \vspace{-2mm}
\end{figure*}

\noindent
\textbf{Medical Image Segmentation:}
Medical image segmentation has progressed from convolutional encoder-decoder models to transformers and state-space designs, but key limitations persist. U-Net~\cite{unet}, UNet++~\cite{2}, Attention U-Net~\cite{3}, and nnU-Net~\cite{4} preserve detail, exploit multiscale features, suppress irrelevant activations, and self-configure effectively, yet all rely on spatially uniform convolutions that struggle with graded lesion boundaries and long-range pulmonary dependencies. Transformer variants, including TransUNet~\cite{5}, Swin-UNet~\cite{6}, and UCTransNet~\cite{7}, improve global or cross-scale modeling, but patch tokenization, fixed windows, and uniform channel attention limit sensitivity to irregular infection patterns. Likewise, Swin-UMamba~\cite{8}, U-Mamba~\cite{9}, built on Mamba~\cite{mamba}, plus SAM2-UNet~\cite{26} and xLSTM-UNet~\cite{25}, offer efficient long-range modeling but remain monomodal and lack graded, evidence-driven token-level adaptation aligned with radiological language for describing infection severity and extent in diffuse pulmonary disease during routine clinical interpretation. \ADD{Generative modeling has also been explored for visual disease recognition beyond medical imaging~\cite{das2025generative}.}

\noindent
\textbf{Vision-Language Models for Medical Segmentation:}
Contrastive vision-language pretraining showed that aligning visual and textual features in a shared embedding space enables strong cross-modal understanding~\cite{12}. In medical imaging, BioViL~\cite{bert} and BioViL-T adapted BERT-style models to radiology reports, but remained focused on report-level classification rather than spatial segmentation. GLoRIA~\cite{14} introduced global-local contrastive learning, yet lacked token-wise alignment, while MedKLIP~\cite{13} used structured clinical entity alignment without propagating linguistic uncertainty to pixel-level predictions. Thus, language supervision improves feature discriminability, but uncertainty-aware transfer to segmentation remains limited. \ADD{Beyond segmentation, adaptive attention-based conditioning and efficient cross-token interactions have been explored in generative frameworks~\cite{das2026unityattentionflownetworks,das2026efficienttextguidedconvolutionaladapter,das2026crosstokenlinearadaptermodules}.}

Building on this, text-guided segmentation methods generally outperform monomodal baselines. \ADD{LAVT~\cite{16} incorporated language-aware attention into vision transformers but used a fixed cross-attention scheme across spatial tokens, ignoring lesion ambiguity.} LViT~\cite{17} fused text across decoder stages but relied on deterministic hard attention, while Ariadne~\cite{18} used static prompt embeddings across scales. SLViT~\cite{19}, STPNet~\cite{33}, BiPVL-Seg~\cite{32}, and cross-modal conditioned reconstruction~\cite{22} improved multiscale fusion, prompting, alignment, or reconstruction, yet retained fixed attention without uncertainty-aware spatial adaptation, \ADD{remaining mismatched to ambiguous pulmonary lesion boundaries.}

\noindent
\textbf{Uncertainty-Aware and Fuzzy Reasoning in Segmentation:}
Uncertainty quantification is increasingly important in medical segmentation due to inherently ambiguous pathological boundaries. Bayesian dropout~\cite{gal2016dropout} and Bayesian QuickNAT~\cite{roy2019bayesian} enabled predictive uncertainty estimation, but only at inference without influencing intermediate features. Monte-Carlo frequency dropout~\cite{zeevi2025frequency} extended this to the frequency domain, yet still treated uncertainty as a sampling property rather than a routing signal. EviVLM~\cite{EviVLM} introduced evidential confidence estimation but applied evidence only at the output level, while ARSeg~\cite{ARSeg} addressed incomplete prompts through input-level robustness. \ADD{UA-VLS~\cite{das2026uncertainty} incorporated uncertainty-aware supervision, while prototype-guided denoising has been explored for multimodal robustness under acoustic shifts~\cite{Shukla_2026}.} Thus, existing approaches largely model ambiguity \ADD{through predictive confidence estimation, uncertainty-aware supervision, or feature correction rather than explicit membership-driven operator routing}.

Fuzzy logic~\cite{zadeh} provides a principled alternative by replacing binary membership with continuous graded membership, embedding uncertainty directly into feature computation and enabling token-level modulation according to regional evidence. This is particularly suitable for pulmonary infection segmentation, where dense consolidations and diffuse ground-glass margins require different computational behaviors. Integrating linear attention~\cite{litela}, structured state-space modeling~\cite{mamba,gu2021efficiently}, and efficient decoder upsampling~\cite{subpixel} provides an efficient architectural foundation for such fuzzy-guided multimodal systems. \ADD{Complementary advances in adaptive learning include relative difficulty-aware diffusion objectives~\cite{das2026saldselfreferencedadvantagelearning,das2026learningrelativedifficultyreducing} and trajectory-informed self-distillation and optimization~\cite{das2026fspo,das2026muonrt}, which adapt training signals rather than spatial operator routing.}

\textit{A principled gap therefore persists in the literature: the systematic co-design of fuzzy membership-driven routing, resolution-adaptive text transformation, and uncertainty-aware cross-modal fusion within a unified segmentation decoder remains largely unexplored.} Monomodal architectures remain blind to clinical language context; multimodal methods that incorporate text rely predominantly on hard-aligned attention without adaptive operator selection; and uncertainty-aware methods \ADD{primarily address ambiguity through prediction or supervision rather than membership-driven routing within the fusion computation itself}. This co-design, specifically for pulmonary pathologies whose graded spatial manifestation demands computation that continuously adapts to regional evidence, is the gap that RaF Network is designed to close.

\section{Methodology}
%%%%%%%%%%%%%%%%%%%%%%%
In this section, we present the proposed architecture. We first provide an \textit{Overview} (\S\ref{sec:overview}) of the framework for visual and textual feature extraction. Next, we introduce the \textit{Multimodal Fuzzy Fusion (MFF) Block} (\S\ref{sec:mff}), which integrates text transformation, visual self-refinement, and cross-modal attention through \textit{Fuzzy Radial Routing Attention} (\S\ref{sec:frra}) and the \textit{Deep State Space Token Mixer} (\S\ref{sec:dstm}). Finally, we describe the \textit{Decoder} (\S\ref{sec:decoder}), which progressively restores spatial resolution to generate the final infection mask.

%%%%%%%%%%%%%%%%%%%%%%%
\subsection{Overview}
\label{sec:overview}
%%%%%%%%%%%%%%%%%%%%%%%

Given a batch of images $\mathbf{I} \in \mathbb{R}^{B \times H \times W \times C_{in}}$
and a clinical text prompt, RaF Network predicts a binary infection mask
$\hat{\mathbf{Y}} \in [0,1]^{B \times H \times W}$.
Multiscale visual features are extracted using a ConvNeXt backbone~\cite{convnext}
pretrained with DINO self-supervised learning~\cite{dinov3}.
The encoder produces $S$ feature maps
$\{\mathbf{F}_s\}_{s=1}^{S}$ at spatial downsampling factors
$\{d_1,\dots,d_S\}$ with channel dimensions $\{C_1,\dots,C_S\}$.
After flattening spatial dimensions, each map is reshaped into a token sequence
$\tilde{\mathbf{F}}_s \in \mathbb{R}^{B \times N_s \times C_s}$,
where $N_s = \frac{H}{d_s} \times \frac{W}{d_s}$
denotes the number of spatial tokens at scale $s$,
and $C_s$ denotes the corresponding channel dimension.
A pretrained language model encodes the prompt into a textual embedding
$\mathbf{T} \in \mathbb{R}^{B \times L \times d_t}$,
which is reused at every decoder stage without additional re-encoding.
The decoder processes features from coarse to fine,
where each stage applies a Multimodal Fuzzy Fusion (MFF) block
followed by upsampling and skip integration.

% \vspace{-3mm}
%%%%%%%%%%%%%%%%%%%%%%%
\subsection{Multimodal Fuzzy Fusion Block}
\label{sec:mff}
%%%%%%%%%%%%%%%%%%%%%%%

The MFF block fuses visual tokens $\mathbf{V} \in \mathbb{R}^{B \times N \times C}$
with the text embedding $\mathbf{T}$ through text transformation,
visual self-refinement, and cross-modal attention.

\noindent\textbf{Text Transformation.}
The text representation is projected to match visual dimensionality and
target sequence length $L'$. A linear mapping followed by GELU activation
transforms the input from $d_t$ to $C$ dimensions, after which a
Deep State Space Token Mixer (DSTM) (\S\ref{sec:dstm}) is applied:
\small
\begin{equation}
    \mathbf{T}' = \sigma\!\left(\text{DSTM}\!\left(\sigma(\mathbf{W}_t
    \mathbf{T} + \mathbf{b}_t)\right)\right) \in \mathbb{R}^{B \times L' \times C},
\end{equation}
where $\sigma(\cdot)$ denotes GELU activation.

\noindent\textbf{Visual Self-Refinement.}
A gating projection $\mathbf{W}_g \in \mathbb{R}^{C \times \kappa C}$ produces
two streams $[\mathbf{V}_a;\, \mathbf{V}_b] = \mathbf{V}\mathbf{W}_g$,
where $\kappa$ controls channel expansion. Stream $\mathbf{V}_a$ undergoes
refinement via Fuzzy Radial Routing Attention (FRRA) (\S\ref{sec:frra})
with positional encoding $\text{PE}(\cdot)$ and normalization $\text{Norm}(\cdot)$:
\begin{equation}
    % \small
    \tilde{\mathbf{V}} = \mathbf{V}_b +
    \text{Norm}\!\left(\text{FRRA}\!\left(\text{PE}\!\left(
    \text{Norm}(\mathbf{V}_a)\right)\right)\right).
\end{equation}

\noindent\textbf{Cross-Modal Fusion.}
The refined tokens query the transformed text through multi-head
cross-attention with learnable scalar $\tau \in \mathbb{R}$:
\begin{equation}
    % \small
    \mathbf{V}' = \tilde{\mathbf{V}} + \tau \cdot
    \text{Norm}\!\left(\text{CrossAttn}\!\left(
    \text{PE}(\text{Norm}(\tilde{\mathbf{V}})),\;
    \text{PE}(\mathbf{T}'),\; \mathbf{T}'\right)\right).
\end{equation}

%%%%%%%%%%%%%%%%%%%%%%%
\subsubsection{Fuzzy Radial Routing Attention}
\label{sec:frra}
%%%%%%%%%%%%%%%%%%%%%%%
Medical images exhibit substantial spatial heterogeneity, where homogeneous tissue regions benefit from global contextual aggregation, while lesion boundaries and fine structures require localized feature extraction. Existing hybrid architectures typically combine attention and convolution through fixed assignments or hard gating mechanisms, forcing each token to be processed predominantly by a single branch. Such binary decisions are often suboptimal because tokens in transitional regions simultaneously require global semantic context and local awareness. 

To address this limitation, FRRA formulates operator selection as a fuzzy inference problem. It computes soft memberships with respect to learnable prototypes and uses fuzzy rules to determine the degree of routing toward global attention or local convolution. \ADD{This enables smooth, content-adaptive transitions between receptive fields by modulating operator selection according to graded regional evidence.} The effectiveness of this design relative to alternative routing strategies is further evaluated in \S~\ref{sec:ablation}.

\noindent\textbf{Branched Operator Design.}
For input $\mathbf{X} \in \mathbb{R}^{B \times N \times C}$, grouped
one-dimensional convolutions with kernel size $k$ and $G$ groups generate
queries, keys, and values. The global operator implements linear
attention~\cite{litela} with kernel function $\phi(\cdot)$:
\begin{equation}
% \small
\mathbf{A}_g =
\frac{\phi(\mathbf{Q})\left(\phi(\mathbf{K})^\top \mathbf{V}\right)}
{\phi(\mathbf{Q})\left(\phi(\mathbf{K})^\top \mathbf{1}\right)+\epsilon}.
\end{equation}
where $\epsilon$ ensures numerical stability. The local operator applies
depthwise convolution with kernel size $k_\ell$ directly on $\mathbf{X}$:
$\mathbf{A}_\ell = \text{DWConv}_{k_\ell}(\mathbf{X})$.

\noindent\textbf{Fuzzy Membership via RBF.}
Let $\{\mathbf{c}_i\}_{i=1}^{M}$ be learnable prototypes in $\mathbb{R}^{C}$ with corresponding bandwidth parameters $\gamma_i$. For a spatial token $\mathbf{v} \in \mathbb{R}^{C}$ from $\mathbf{X}$, the membership degree with respect to the $i$th prototype is defined as:
\begin{equation}
    % \small
    \mu_i(\mathbf{v}) = \exp\!\left(-\gamma_i\,
    \|\mathbf{v} - \mathbf{c}_i\|^2\right), \quad \gamma_i > 0.
\end{equation}

\noindent\textbf{Rule-Based Routing.}
A set of $R$ fuzzy rules associates subsets
$\pi_r \subset \{1,\dots,M\}$ with learnable scalar preferences
$\rho_r^g,\, \rho_r^\ell \in \mathbb{R}$.
The firing strength of each rule is computed via the product t-norm:
$\alpha_r(\mathbf{v}) = \prod_{j \in \pi_r} \mu_j(\mathbf{v})$.
Non-negative routing preferences are obtained via softplus,
$\tilde{\rho}_r^g = \ln(1 + e^{\rho_r^g})$ and
$\tilde{\rho}_r^\ell = \ln(1 + e^{\rho_r^\ell})$,
guaranteeing $w_g \in [0,1)$.
The token-level routing weight
$\mathbf{w}_g \in \mathbb{R}^{B \times N \times 1}$,
broadcast over the channel dimension, and the final output are:
\begin{equation}
% \small
\begin{aligned}
w_g(\mathbf{v}) &=
\frac{\displaystyle\sum_r \alpha_r(\mathbf{v})\,\tilde{\rho}_r^g}
{\displaystyle\sum_r \alpha_r(\mathbf{v})\,
\bigl(\tilde{\rho}_r^g + \tilde{\rho}_r^\ell\bigr) + \epsilon}, \\[6pt]
\text{FRRA}(\mathbf{X}) &=
\mathbf{w}_g \odot \mathbf{A}_g +
(1 - \mathbf{w}_g) \odot \mathbf{A}_\ell.
\end{aligned}
\end{equation}

%%%%%%%%%%%%%%%%%%%%%%%
\subsubsection{Deep State Space Token Mixer}
\label{sec:dstm}
\begin{table*}[t]
\centering
\caption{Comparison of SoTA methods across 3 datasets, including Trainable Parameters and FLOPs. Metrics include Dice score (\%) and mean Intersection over Union (mIoU, \%). RaF Network reports single-run performance in the first row and mean $\pm$ std over 3 seeds in the second row. $\dagger$ denotes significant improvement over the next best method ($p<0.05$). \textbf{Bold}: best values.}
\vspace{-2mm}
\label{tab:results}
\resizebox{0.9\textwidth}{!}{%
\begin{tabular}{@{}c|l|c|c|c|c|c|c|c|c@{}}
\toprule
\multirow{2}{*}{\textbf{Modality}} &
\multirow{2}{*}{\textbf{Method}} &
\multirow{2}{*}{\textbf{Params (M)}} &
\multirow{2}{*}{\textbf{FLOPs (G)}} &
\multicolumn{2}{c|}{\textbf{QATA-COV19}} &
\multicolumn{2}{c|}{\textbf{MosMedData++}} &
\multicolumn{2}{c}{\textbf{Kvasir-Seg}} \\
\cmidrule(l){5-10}
& & & &
\textbf{Dice (\%)} & \textbf{mIoU (\%)} &
\textbf{Dice (\%)} & \textbf{mIoU (\%)} &
\textbf{Dice (\%)} & \textbf{mIoU (\%)} \\
\midrule

\multirow{12}{*}{\rotatebox{90}{\textbf{MonoModels}}}
& U-Net~\cite{1}             & 14.80  & 50.30  & 78.91 & 69.32 & 64.30 & 50.50 & 82.33 & 74.26 \\
& UNet++~\cite{2}            & 74.50  & 94.60  & 79.47 & 70.05 & 71.63 & 58.14 & 82.79 & 73.94 \\
& AttUNet~\cite{3}           & 34.90  & 101.90 & 79.11 & 69.83 & 66.07 & 52.68 & 82.94 & 74.17 \\
& nnUNet~\cite{4}            & 19.10  & 412.70 & 80.30 & 70.62 & 72.32 & 60.14 & 84.22 & 75.41 \\
& TransUNet~\cite{5}         & 105.00 & 56.70  & 78.44 & 68.84 & 71.13 & 58.28 & 90.53 & 85.94 \\
& Swin-Unet~\cite{6}         & 82.30  & 67.30  & 77.85 & 68.07 & 63.19 & 49.93 & 89.09 & 85.84 \\
& UCTransNet~\cite{7}        & 65.60  & 63.20  & 79.00 & 69.34 & 65.71 & 52.55 & 91.04 & 87.31 \\
& Swin-UMamba~\cite{8}       & 60.00  & 68.00  & 80.02 & 70.11 & 65.31 & 51.28 & 79.43 & 68.63 \\
& U-Mamba~\cite{9}            & 18.51  & 375.78 & 80.51 & 70.89 & 65.88 & 52.17 & 89.81 & 85.14 \\
& MedSegDiff~\cite{msd}      & 25.00  & 1770.00& 81.37 & 71.42 & 73.18 & 60.67 & 85.26 & 76.54 \\
& MedSegDiff-V2~\cite{msdv2} & 46.00  & 983.00  & 84.63 & 74.28 & 75.91 & 62.34 & 88.47 & 80.19 \\
& MedVisionLlama~\cite{mvl}  & 223.67 & 462.30 & 82.14 & 72.69 & 74.53 & 61.08 & 89.72 & 84.31 \\
\midrule

\multirow{17}{*}{\rotatebox{90}{\textbf{Multimodal}}}
& ConVIRT~\cite{10}          & 35.20  & 44.60  & 79.45 & 70.29 & 71.92 & 59.52 & 89.24 & 83.01 \\
& TGANet~\cite{11}           & 19.80  & 41.90  & 79.66 & 70.61 & 71.63 & 59.00 & 89.76 & 83.20 \\
& BiomedClip~\cite{13}       & 87.00  & 105.30 & 87.75 & 78.10 & 66.33 & 50.27 & 85.34 & 77.60 \\
& GLoRIA~\cite{14}           & 45.60  & 60.80  & 79.83 & 70.54 & 72.36 & 60.12 & 86.10 & 77.93 \\
& ViLT~\cite{15}             & 87.40  & 55.90  & 79.45 & 70.02 & 72.10 & 59.85 & 86.42 & 76.91 \\
& LAVT~\cite{16}             & 118.60 & 83.80  & 79.15 & 69.73 & 73.10 & 60.14 & 87.16 & 74.72 \\
& LViT~\cite{17}             & 29.70  & 54.10  & 83.40 & 74.89 & 74.32 & 61.03 & 87.59 & 75.16 \\
& Ariadne~\cite{18}          & 43.95  & 22.36  & 88.06 & 79.00 & 78.29 & 64.44 & 90.45 & 82.34 \\
& SLViT~\cite{19}            & 131.50 & 51.10  & 79.10 & 68.71 & 72.36 & 60.55 & 89.88 & 83.03 \\
& DMMI~\cite{20}             & 114.60 & 63.30  & 83.85 & 75.42 & 74.78 & 61.59 & 90.96 & 83.41 \\
& RefSegformer~\cite{21}     & 195.00 & 103.60 & 83.93 & 75.34 & 74.81 & 61.46 & 90.57 & 83.69 \\
& RecLMIS~\cite{22}          & 23.70  & 24.10  & 84.93 & 76.86 & 77.26 & 64.95 & 86.58 & 77.08 \\
& LGA~\cite{23}              & \textbf{8.24} & 382.17 & 84.40 & 76.05 & 62.30 & 75.43 & 89.82 & 83.25 \\
& ARSeg~\cite{ARSeg}         & 30.40  & 32.20  & 84.09 & 72.64 & 73.24 & 59.82 & 89.26 & 81.68 \\
& EviVLM~\cite{EviVLM}       & 63.60  & 42.10  & 85.79 & 77.34 & 77.64 & 65.81 & 87.88 & 75.90 \\
\cmidrule(l){2-10}

& \multirow{2}{*}{\textbf{RaF Network (Ours)}$^{\dagger}$}
& \multirow{2}{*}{41.72}
& \multirow{2}{*}{\textbf{9.06}}
& \textbf{91.54} & \textbf{83.71}
& \textbf{79.42} & \textbf{66.51}
& \textbf{92.88} & \textbf{88.79} \\

& & & 
& \cellcolor{gray!35}90.72$\pm 0.18$
& \cellcolor{gray!35}83.02$\pm 0.29$
& \cellcolor{gray!35}78.60$\pm 0.15$
& \cellcolor{gray!35}65.82$\pm 0.19$
& \cellcolor{gray!35}92.06$\pm 0.17$
& \cellcolor{gray!35}88.10$\pm 0.26$ \\

\bottomrule
\end{tabular}}
\vspace{-4mm}
\end{table*}
%%%%%%%%%%%%%%%%%%%%%%%
Clinical prompts often contain long, compositional descriptions in which diagnostically relevant cues are distributed across the sequence. Applying cross-attention to the full text sequence at every decoder stage is computationally expensive and introduces substantial redundancy, while aggressive pooling may discard sequential dependencies that determine clinical meaning. DSTM addresses this challenge by modeling the prompt as a structured sequence through selective state space dynamics.
 
DSTM applies $D_s$ stacked Selective State Space layers~\cite{mamba} to transform representations while adapting sequence length from $L$ to $L'$. Its hidden state acts as a compact memory that progressively accumulates contextual evidence, enabling long-range interactions to be encoded without explicit pairwise attention. Simultaneously, the projection from length $L$ to $L'$ produces a scale-aware textual representation whose granularity matches the current decoder stage. The two-layer residual design first captures broad semantic dependencies and then refines them through a second state space transformation, while the gated branch $\mathbf{p} \odot \sigma(\mathbf{z})$ selectively amplifies clinically relevant concepts and suppresses less informative content. Consequently, DSTM generates compact yet semantically enriched text tokens that are better aligned with visual decoding than either full-sequence attention or pooling-based alternatives.

Each layer $\mathcal{S}_l$ receives input $\mathbf{h} \in \mathbb{R}^{B \times L_{\text{in}} \times C}$, transposed to channel-first format, and projected to an expanded representation that is split into two branches $\mathbf{p},\, \mathbf{z} \in \mathbb{R}^{B \times C'/2 \times L_{\text{in}}}$, where $C'$ denotes the expanded intermediate channel dimension. Both branches undergo depthwise convolution with kernel $k_s$ followed by $\tanh$ activation. Branch $\mathbf{p}$ then undergoes selective state space evolution with input-dependent parameters $\Delta,\, \mathbf{B},\, \mathbf{C}_{\mathrm{ssm}}$~\cite{mamba}, producing a sequence-evolved representation $\mathbf{y}$. Branch $\mathbf{z}$ serves as a learned contextual complement, and the two are concatenated along the channel axis as $[\mathbf{y};\, \mathbf{z}] \in \mathbb{R}^{B \times C' \times L_{\text{in}}}$. A final linear projection then maps the concatenated representation to length $L_{\text{out}}$, simultaneously compressing the sequence and aligning its granularity with the current decoder scale. For $D_s = 2$, residual composition yields:
\begin{equation}
    % \small
    \mathbf{h}_1 = \mathcal{S}_1(\mathbf{h}),
    \qquad
    \text{DSTM}(\mathbf{h}) = \mathbf{h}_1 + \mathcal{S}_2(\mathbf{h}_1).
\end{equation}

%%%%%%%%%%%%%%%%%%%%%%%

\subsection{Decoder}
\label{sec:decoder}
%%%%%%%%%%%%%%%%%%%%%%%
The decoder progressively upsamples fused features to the original $(H,W)$ resolution over $S$ stages. At each stage, MFF outputs are reshaped into spatial maps, upsampled via transposed convolution with stride $r_s$, concatenated with encoder skip connections, and refined using convolution normalization activation blocks. The final stage restores full resolution through subpixel rearrangement with factor $r_f$, followed by a $1 \times 1$ convolution and sigmoid activation to generate $\hat{\mathbf{Y}}$. Training minimizes the Dice loss between the predicted mask $\hat{\mathbf{Y}}$ and ground truth mask $\mathbf{Y}$:
\begin{equation}
    % \small
    \mathcal{L}_{\mathrm{Dice}} = 1 -
    \frac{2\displaystyle\sum_{i,j} Y_{ij}\,\hat{Y}_{ij} + \epsilon}
    {\displaystyle\sum_{i,j} Y_{ij}
    + \displaystyle\sum_{i,j} \hat{Y}_{ij} + \epsilon},
\end{equation}
where $\epsilon$ is a smoothing constant that prevents numerical
instability in the degenerate case of an empty prediction or
ground-truth mask.

%%%%%%%%%%%%%%%%%%%%%%%%%%%%%%%%%%%%
\vspace{-2mm}
\section{Experiments}
%%%%%%%%%%%%%%%%%%%%%%%%%%%%%%%%%%%%
In this section, we evaluate the effectiveness and efficiency of the  RaF Network on three benchmark medical image segmentation datasets.

\subsection{Dataset}
% Experiments are conducted on three publicly available benchmarks spanning multiple medical imaging modalities. \textbf{QaTa-COV19}~\cite{48degerli2022osegnet} contains 9,258 chest X-ray images with annotated COVID-19 infection regions and corresponding radiology report descriptions from LViT~\cite{17}. \textbf{MosMed++}~\cite{morozov2020mosmeddata,hofmanninger2020automatic} comprises 2,729 chest CT scans with infection severity annotations and associated textual descriptions from LViT~\cite{17}. \textbf{Kvasir-SEG}~\cite{kvasir_dataset} consists of 1,000 high-resolution gastrointestinal endoscopy images with pixel-wise polyp annotations and natural language descriptions introduced by MedVLSM~\cite{medvlsm}. For fair comparison, we adopt the official training, validation, and testing splits provided by LViT~\cite{17} and MedVLSM~\cite{medvlsm}. \ADD{All text prompts are report-derived and fixed per image across splits, ensuring mask-independent testing.}

Experiments are conducted on three publicly available benchmarks spanning multiple medical imaging modalities. \textbf{QaTa-COV19}~\cite{48degerli2022osegnet} contains 9,258 chest X-ray images with annotated COVID-19 infection regions and corresponding radiology report descriptions from LViT~\cite{17}. \textbf{MosMed++}~\cite{morozov2020mosmeddata,hofmanninger2020automatic} comprises 2,729 chest CT scans with infection severity annotations and associated textual descriptions from LViT~\cite{17}. \textbf{Kvasir-SEG}~\cite{kvasir_dataset} consists of 1,000 high-resolution gastrointestinal endoscopy images with pixel-wise polyp annotations and natural language descriptions introduced by MedVLSM~\cite{medvlsm}. For fair comparison, we adopt the official training, validation, and testing splits provided by LViT~\cite{17} and MedVLSM~\cite{medvlsm}. \ADD{We use the fixed image-associated textual descriptions provided by these protocols; RaF Network neither generates nor modifies the prompts, and segmentation masks are used only for supervision and evaluation.}

% \vspace{1mm}
% \noindent
\subsection{Training Details}
All experiments adhere to a unified training protocol for all datasets to ensure fair and consistent evaluation. Input images are resized to $224 \times 224$, facilitating architectural compatibility and consistent spatial representation across various input modalities. Training is conducted for a maximum of 200 epochs. Early stopping is incorporated after 20 epochs without improvement on the validation set, with a minimum of 20 epochs to ensure stable convergence in the initial stages. A batch size of 32 is used for all experiments. Optimization is performed using AdamW, which separates weight decay from gradient updates, making it particularly suitable for transformer-based architectures. Initial learning rates of $5 \times 10^{-4}$ are used for MosMed++ and $3 \times 10^{-4}$ for QaTa-COV19. A cosine annealing schedule is employed to reduce the learning rate to $1 \times 10^{-6}$. \ADD{For computational comparisons, parameter counts and FLOPs are measured using the same input resolution and accounting protocol across methods; detailed measurement settings, latency, and throughput results are provided in the supplementary.}

%%%%%%%%%%%%%%%%%%%%%%%%%%%%%%%%%%%%%%%%%%%%%%%%%%%
\vspace{-2mm}
\section{Results and Discussion}

%%%%%%%%%%%%%%%%%%%%%%%%%%%%%%%%%%%%%%%%%%%%%%%%%%%%%%%%%%%%%%%%
\begin{figure*}[t]
    % \vspace{-3mm}
    \centering
    \includegraphics[width=\linewidth]{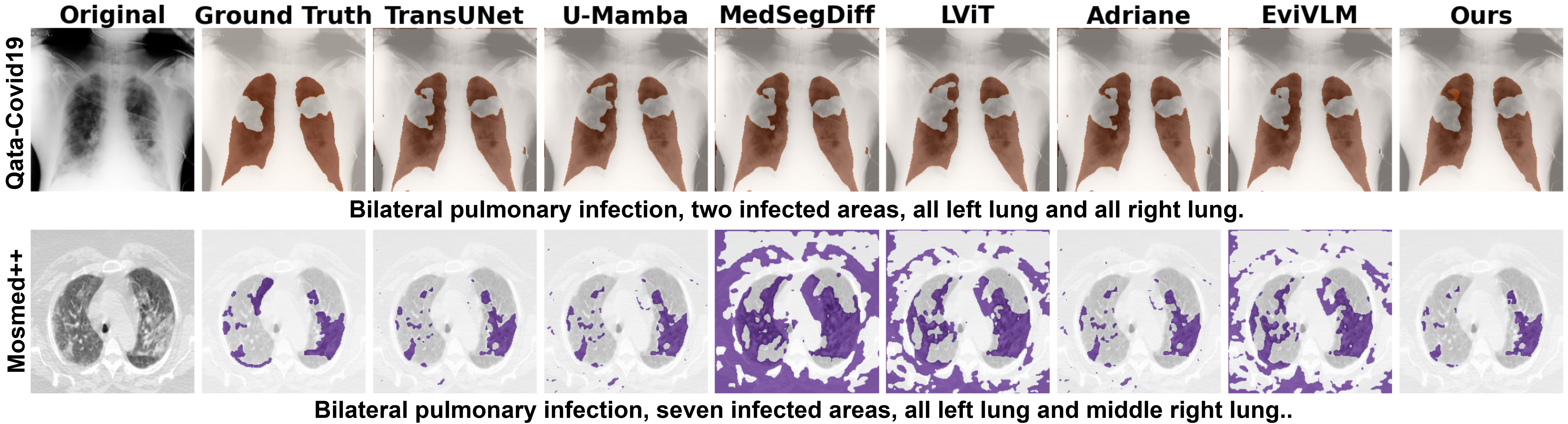}
    % \vspace{-2mm}
    \captionof{figure}{Qualitative segmentation results of RaF Network and competing methods on representative samples from QaTa-COV19 (top) and MosMed++ (bottom). Ground truth masks are shown for reference.}
    \label{fig:qsamples}
    \vspace{3mm}
    \includegraphics[width=\linewidth]{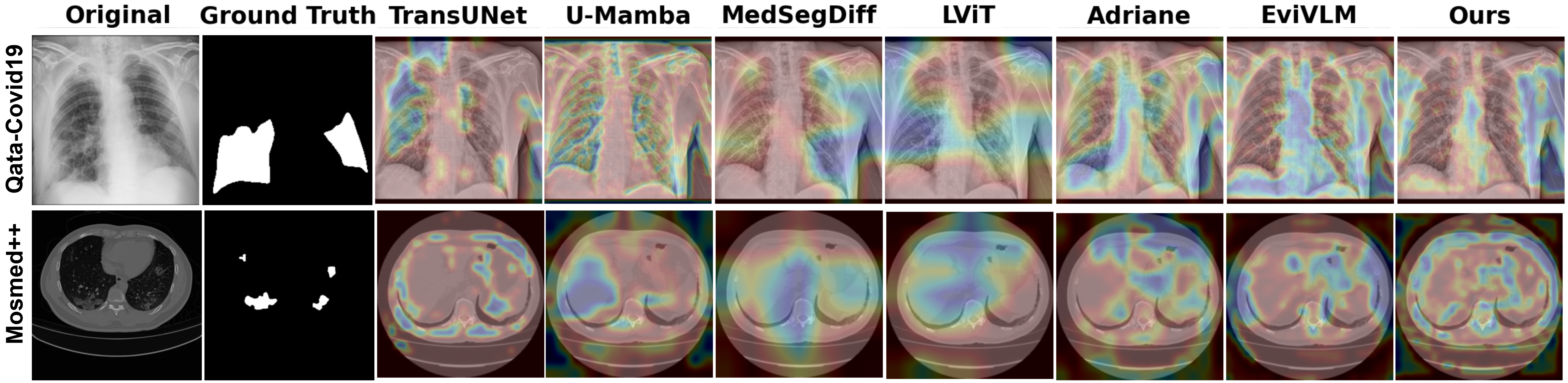}
    % \vspace{-2mm}
    \captionof{figure}{GradCAM activation maps of RaF Network and baseline methods on QaTa-COV19 (top) and MosMed++ (bottom), illustrating the spatial focus of each model relative to the annotated infection regions.}
    \label{fig:gradcam}
    \vspace{-2mm}
\end{figure*}
%%%%%%%%%%%%%%%%%%%%%%%%%%%%%%%%%%%%%%%%%%%%%%%%%%%%%%%%%%%%%%%%

In this section, we present a comprehensive evaluation of RaF Network through quantitative scores and qualitative visual analysis across benchmark datasets.

% \begin{figure*}[t]
%     \vspace{-3mm}
%     \centering
%     \includegraphics[width=\linewidth]{Images/qsamples.png}
%     \caption{Qualitative segmentation results of RaF Network and competing methods on representative samples from QaTa-COV19 (top) and MosMed++ (bottom). Ground truth masks are shown for reference.}
%     \label{fig:qsamples}
%     % \vspace{-5mm}
% \end{figure*}

% \begin{figure*}[t]
%     \centering
%     \includegraphics[width=0.98\linewidth]{Images/gradcam.png}
%     \caption{GradCAM activation maps of RaF Network and baseline methods on QaTa-COV19 (top) and MosMed++ (bottom), illustrating the spatial focus of each model relative to the annotated infection regions.}
%     \label{fig:gradcam}
%     \vspace{-2mm}
% \end{figure*}

\noindent
\textbf{Quantitative Results: }
As can be seen in Table~\ref{tab:results}, all previous monomodal and multimodal approaches either trade off accuracy for efficiency or incur heavy computational overhead for marginal improvements. Monomodal methods such as MedSegDiff-V2 and MedVisionLlama achieve 84.63\% and 82.14\% Dice on QaTa-COV19, but at the cost of 983G and 462G FLOPs, respectively, while heavy transformer models like RefSegformer (195M parameters) and SLViT (131.5M parameters) yield only marginal gains. In contrast, RaF Network surpasses all prior performance-efficiency trade-offs by achieving \textbf{91.54\%} Dice and \textbf{83.71\%} mIoU on QaTa-COV19, and \textbf{79.42\%} Dice and \textbf{66.51\%} mIoU on MosMedData++, outperforming Ariadne by 3.48\% and 1.13\% Dice, and EviVLM by 5.75\% Dice on QaTa-COV19, \ADD{while requiring only 9.06G FLOPs and 41.72M parameters, with the lowest computational cost among all compared methods.} \ADD{To further assess performance across imaging domains, we evaluate on Kvasir-SEG, where RaF Network attains \textbf{92.88\%} Dice and \textbf{88.79\%} mIoU, outperforming UCTransNet (91.04\%) and DMMI (90.96\%), demonstrating the applicability of graded membership routing across datasets with diverse imaging characteristics and lesion morphologies. The multi-seed evaluation further confirms the consistency of RaF Network, with mean $\pm$ std. results of $90.72\pm0.18\%$ Dice and $83.02\pm0.29\%$ mIoU on QaTa-COV19, $78.60\pm0.15\%$ Dice and $65.82\pm0.19\%$ mIoU on MosMedData++, and $92.06\pm0.17\%$ Dice and $88.10\pm0.26\%$ mIoU on Kvasir-SEG, indicating stable performance across random seeds.}

% \vspace{-2mm}
\noindent
\textbf{Qualitative Results:}
In Figure~\ref{fig:qsamples}, we display the visual segmentation outcomes of our proposed method, RaF Network, in comparison to state-of-the-art baselines on the QaTa-COV19 and MosMed++ datasets. For both X-ray and CT imaging modalities, it is evident that our predicted masks correlate well with the ground truth. TransUNet and U-Mamba, previous models, are seen to be largely incapable of segmenting fine details of lesions, whereas MedSegDiff suffers from severe over-segmentation and noise. RaF Network, on the other hand, produces clean, contiguous, and anatomically consistent masks. Even when compared to strong multimodal baselines such as Ariadne and EviVLM, RaF Network effectively suppresses background artifacts while retaining complex infection topologies.
To further understand the behaviour of the model, we also look at the feature activation maps provided by GradCAM (Figure~\ref{fig:gradcam}). The feature activation maps for the baseline models show diffuse and scattered patterns, often activating on healthy lung tissue or background regions. In contrast, the feature activation maps for RaF Network show very localized and concentrated activation at specific coordinates defined by the ground truth for lesions.

\newcolumntype{C}[1]{>{\centering\arraybackslash}m{#1}}

\begin{figure*}[t]
\centering

% Figure (30%)
\begin{minipage}[t]{0.35\textwidth}
    \vspace{-3mm}
    \centering
    \includegraphics[width=\linewidth, height=4.5cm]{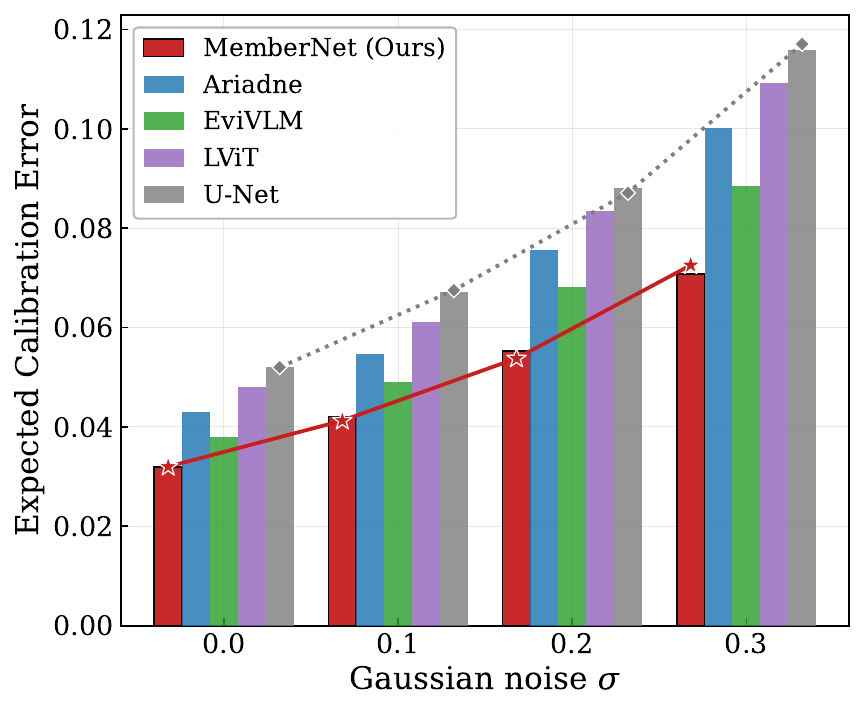}
    \captionof{figure}{Calibration Robustness under Gaussian Noise}
    \label{fig:robutness}
\end{minipage}
\hfill
% Table (68%)
\begin{minipage}[t]{0.58\textwidth}
    \vspace{-3mm}
    \centering

    \captionof{table}{Ablation study of RaF Network on QaTa-COV19 and MosMed++. 
    \textbf{Bold}: best values.}
    \label{tab:ablation}
    \vspace{-2mm}

    \resizebox{\linewidth}{!}{%
    \begin{tabular}{@{}C{1.5cm}|C{1.2cm}|C{5.2cm}|C{1.6cm}|C{1.6cm}|C{1.6cm}|C{1.6cm}@{}}
        \toprule

        \multirow{2}{*}{\textbf{Type}} &
        \multirow{2}{*}{\textbf{Case}} &
        \multirow{2}{*}{\textbf{Variant}} &
        \multicolumn{2}{c|}{\textbf{QaTa-COV19}} &
        \multicolumn{2}{c}{\textbf{MosMed++}} \\

        \cmidrule(l){4-7}

        & & &
        \textbf{Dice (\%)} &
        \textbf{mIoU (\%)} &
        \textbf{Dice (\%)} &
        \textbf{mIoU (\%)} \\

        \midrule

        \multirow{5}{*}{\rotatebox{90}{\textbf{Removal}}}
        & C1 & FRRA$\rightarrow$MHSA
        & 89.21 & 81.34 & 77.81 & 64.93 \\

        & C2 & DSTM$\rightarrow$Linear Projection
        & 89.47 & 81.58 & 78.03 & 65.17 \\

        & C3 & w/o Fuzzy Routing (fixed equal-weight)
        & 90.12 & 82.40 & 78.56 & 65.74 \\

        & C4 & w/o MFF
        & 87.63 & 79.05 & 76.14 & 63.28 \\

        & C5 & w/o Text
        & 86.94 & 78.21 & 75.89 & 62.74 \\

        \midrule

        \multirow{6}{*}{\rotatebox{90}{\textbf{Replacement}}}
        & C6 & Fuzzy $\rightarrow$ Linear Routing
        & 90.85 & 83.02 & 79.10 & 66.15 \\

        & C7 & FRRA with Axial Attention
        & 89.58 & 81.72 & 77.94 & 65.08 \\

        & C8 & FRRA with Deformable Attention
        & 89.83 & 82.01 & 78.21 & 65.39 \\

        & C9 & DSTM with Bi-LSTM
        & 89.94 & 82.15 & 78.37 & 65.52 \\

        & C10 & DSTM with Transformer Encoder
        & 90.31 & 82.63 & 78.74 & 65.88 \\

        & C11 & Cross-Attention with Additive Fusion
        & 87.12 & 78.64 & 75.41 & 62.19 \\

        \midrule

        \textbf{Full}
        & --
        & \textbf{RaF}
        & \textbf{91.54}
        & \textbf{83.71}
        & \textbf{79.42}
        & \textbf{66.51} \\

        \bottomrule
    \end{tabular}%
    }

\end{minipage}

\vspace{-3mm}
\end{figure*}
\vspace{-1mm}
\subsection{Ablation Study}
\label{sec:ablation}
\vspace{-1mm}

To validate each design decision in RaF Network, we conduct a two-pronged ablation study comprising (i)~\textit{Removal Experiments}, which deactivate individual components, and (ii)~\textit{Replacement Experiments}, which substitute proposed modules with comparable alternatives. All cases are trained under identical hyperparameters on both QaTa-COV19 and MosMed++. Results are reported in Table~\ref{tab:ablation}.

% \noindent\textbf{Removal Experiments.}
% In order to quantify the contribution of each component, we evaluate five removal variants. Replacing FRRA with standard multi-head self-attention (\textbf{C1}) removes fuzzy membership-based routing and reduces Dice by approximately 2.3\% on QaTa-COV19 and 1.6\% on MosMed++, highlighting the importance of adaptive token routing for spatially heterogeneous lesions. Substituting the Deep State Space Token Mixer with a single linear projection (\textbf{C2}) produces a comparable degradation, indicating that selective state space modeling captures structured long-range linguistic dependencies beyond simple feature transformation. Replacing rule-based fuzzy routing with a fixed equal-weight fusion of global and local branches (\textbf{C3}) isolates the benefit of evidence-driven adaptive routing over naive operator combination. Removing the entire Multimodal Fuzzy Fusion block (\textbf{C4}) results in the largest performance drop, demonstrating the importance of text-guided visual refinement. Finally, discarding the text branch (\textbf{C5}) confirms the value of clinical language supervision, particularly for delineating ambiguous infection boundaries where visual evidence alone is insufficient.

\noindent\textbf{Removal Experiments.}
In order to quantify the contribution of each component, we evaluate five removal variants. \ADD{Replacing FRRA with standard multi-head self-attention (\textbf{C1}) removes fuzzy membership-based routing and reduces Dice by approximately 2.3\% on QaTa-COV19 and 1.6\% on MosMed++, indicating the benefit of adaptive operator routing for spatially heterogeneous lesions.} Substituting the Deep State Space Token Mixer with a single linear projection (\textbf{C2}) produces a comparable degradation, indicating that selective state space modeling captures structured long-range linguistic dependencies beyond simple feature transformation. \ADD{Replacing rule-based fuzzy routing with a fixed equal-weight fusion of global and local branches (\textbf{C3}) shows the benefit of input-adaptive routing over fixed operator combination. To further isolate the contribution of fuzzy routing from generic adaptive gating, we replace FRRA with a learned non-fuzzy linear gate (\textbf{C6}) that adaptively combines the same global and local branches.} Removing the entire Multimodal Fuzzy Fusion block (\textbf{C4}) results in the largest performance drop, demonstrating the importance of text-guided visual refinement. \ADD{Finally, discarding the text branch (\textbf{C5}) reduces Dice from 91.54\% to 86.94\% on QaTa-COV19 and from 79.42\% to 75.89\% on MosMed++, confirming that RaF Network benefits from the provided text modality.}

\vspace{1mm}
\noindent\textbf{Replacement Experiments.}
We further evaluate alternative designs by replacing proposed modules with established counterparts. Replacing the fuzzy routed dual-branch operator with axial self-attention~\cite{axialattn} (\textbf{C7}) degrades performance, indicating that the gain arises from adaptive fuzzy routing rather than global attention alone. Substituting FRRA with deformable attention~\cite{deformable} (\textbf{C8}) yields a similar decline, suggesting that membership-driven operator selection provides a complementary inductive bias beyond adaptive spatial sampling. Replacing the selective state space layers with a bidirectional LSTM of comparable capacity (\textbf{C9}) validates the superiority of selective state spaces for modeling structured clinical semantics with lower computational cost. Likewise, replacing DSTM with a two-layer transformer encoder of equivalent depth (\textbf{C10}) confirms that sub-quadratic selective state space modeling is both more efficient and more expressive than quadratic self-attention for clinical prompts. Finally, replacing cross-attention in the MFF block with channel-wise addition of projected text and visual features (\textbf{C11}) removes explicit query-key-value alignment and produces the largest degradation, underscoring the importance of structured

\vspace{1mm} 
\noindent\textbf{Calibration Robustness.}
To assess robustness, we measure Expected Calibration Error (ECE) from the clean setting ($\sigma=0.0$) to progressively noisier inputs. Figure~\ref{fig:robutness} shows that RaF Network consistently achieves the lowest ECE and exhibits the smallest degradation as noise increases, demonstrating superior calibration and reliability.\ADD{The \textbf{(C6)} comparison further supports the specific contribution of fuzzy routing.}

\vspace{-1mm}
\section{Conclusion}
\label{sec:conclusion}
\vspace{-1mm}

In this work, we introduced \emph{RaF Network}, a text-guided segmentation framework that establishes a principled connection between uncertainty-aware reasoning and adaptive visual processing. The proposed Multimodal Fuzzy Fusion block integrates Fuzzy Radial Routing Attention, a Deep State Space Token Mixer, and structured cross-modal attention to adaptively route visual tokens through learnable membership functions while aligning textual and visual representations across decoder scales. Extensive experiments demonstrate SoTA performance with the lowest FLOPs among competing methods, while ablation studies validate the independent and complementary contributions of each component. Despite these promising results, generalization across diverse imaging domains and the incorporation of explicit supervision for fuzzy prototype learning remain open challenges. Future work will investigate cross-domain generalization, semantically grounded membership supervision for improved interpretability, and semi-supervised extensions for data-scarce segmentation settings.

% \newpage
% \clearpage
{
    \small
    \bibliographystyle{ieeenat_fullname}
    \bibliography{main}
}

% \newpage
\clearpage
% WACV 2027 Paper Template
% Based on the ICCV 2025 template with WACV-specific details.

% \documentclass[10pt,twocolumn,letterpaper]{article}

% %%%%%%%%% PAPER TYPE -- PLEASE UPDATE FOR FINAL VERSION
% % \usepackage[review,algorithms]{wacv}      % Review version: algorithms track
% \usepackage[review,applications]{wacv}      % Review version: applications track
% % \usepackage[review,datasets]{wacv}         % Review version: datasets track
% % \usepackage{wacv}                         % Camera-ready version
% % \usepackage[pagenumbers]{wacv}             % Force page numbers, e.g., arXiv version

% % Import additional packages before hyperref
% \input{preamble}

% %%%%%%%%% FONTS AND ENCODING
% \usepackage{mathptmx}
% \usepackage[utf8]{inputenc}
% \usepackage[T1]{fontenc}

% %%%%%%%%% MATHEMATICS
% \usepackage{amsmath}
% \usepackage{amssymb}

% %%%%%%%%% FIGURES AND FLOATS
% \usepackage{graphicx}
% \usepackage{subcaption}
% \usepackage{float}
% \usepackage{flafter}
% \usepackage{placeins}
% \usepackage[section]{placeins}

% %%%%%%%%% TABLES
% \usepackage{multirow}
% \usepackage{booktabs}
% \usepackage{tabularx}
% \usepackage{array}
% \usepackage{makecell}
% \usepackage{cuted}

\renewcommand{\arraystretch}{1}
\newcolumntype{C}[1]{>{\centering\arraybackslash}p{#1}}
\newcolumntype{Y}{>{\centering\arraybackslash}X}
\newcolumntype{Z}{>{\raggedright\arraybackslash}X}

% %%%%%%%%% TEXT UTILITIES
% \usepackage{verbatim}
% \usepackage{enumitem}
% \usepackage{color}
% \usepackage{soul}
% \usepackage[normalem]{ulem}
% \usepackage{caption}

% %%%%%%%%% COLORS, BOXES, AND ICONS
% \usepackage[dvipsnames]{xcolor}
% \usepackage[most]{tcolorbox}
% \usepackage{pifont}
% \usepackage{fontawesome5}

% \newcommand*{\one}{\textcolor{cyan}}
% \newcommand*{\two}{\textcolor{red}}
% \newcommand*{\three}{\textcolor{magenta}}

% \definecolor{wacvblue}{rgb}{0.21,0.49,0.74}

% %%%%%%%%% HYPERLINKS
% \usepackage[pagebackref,breaklinks,colorlinks,allcolors=wacvblue]{hyperref}

%%%%%%%%% PAPER ID -- PLEASE UPDATE
\def\wacvPaperID{2246}
\def\confName{WACV}
\def\confYear{2027}

\makeatletter
\makeatother

% %%%%%%%%% REVISION COLORS AND COMMANDS
% \renewcommand{\REMOVE}[1]{{\color{red}\sout{#1}}}
% \renewcommand{\ADD}[1]{{\color{blue}#1}}
% \renewcommand{\REPLACE}[2]{\REMOVE{#1}{\color{ForestGreen}#2}}
% \providecommand{\COMMENT}[1]{}

% %%%%%%%%% TITLE -- PLEASE UPDATE
% \title{Fuzzy Radial Sets for Operator Routing in Text-Guided Segmentation}

% \begin{document}
\maketitlesupplementary

% \maketitlesupplementary
% \setcounter{section}{0}
% \setcounter{figure}{0}
% \setcounter{table}{0}

% \begin{strip*}
%     \centering
%     \includegraphics[width=\textwidth]{fuzzy/fig7.pdf}
%     \captionof{figure}{Qualitative visualization of the FRRA mechanism on (a) a QaTa-COV19 chest X-ray (top) and (b) a MosMedData axial CT slice (bottom). Each row shows, from left to right, the input, ground-truth mask, operator routing $w_g$ (blue: local convolution, red: global attention), dominant fuzzy-set membership $\mu_i(v)$, and the prototype map corresponding to the strongest of eight learned prototypes.}
%     \label{fig:fuzzy_mechanism}
% \end{strip*}

\begin{figure*}
    \centering
    \includegraphics[width=0.85\linewidth]{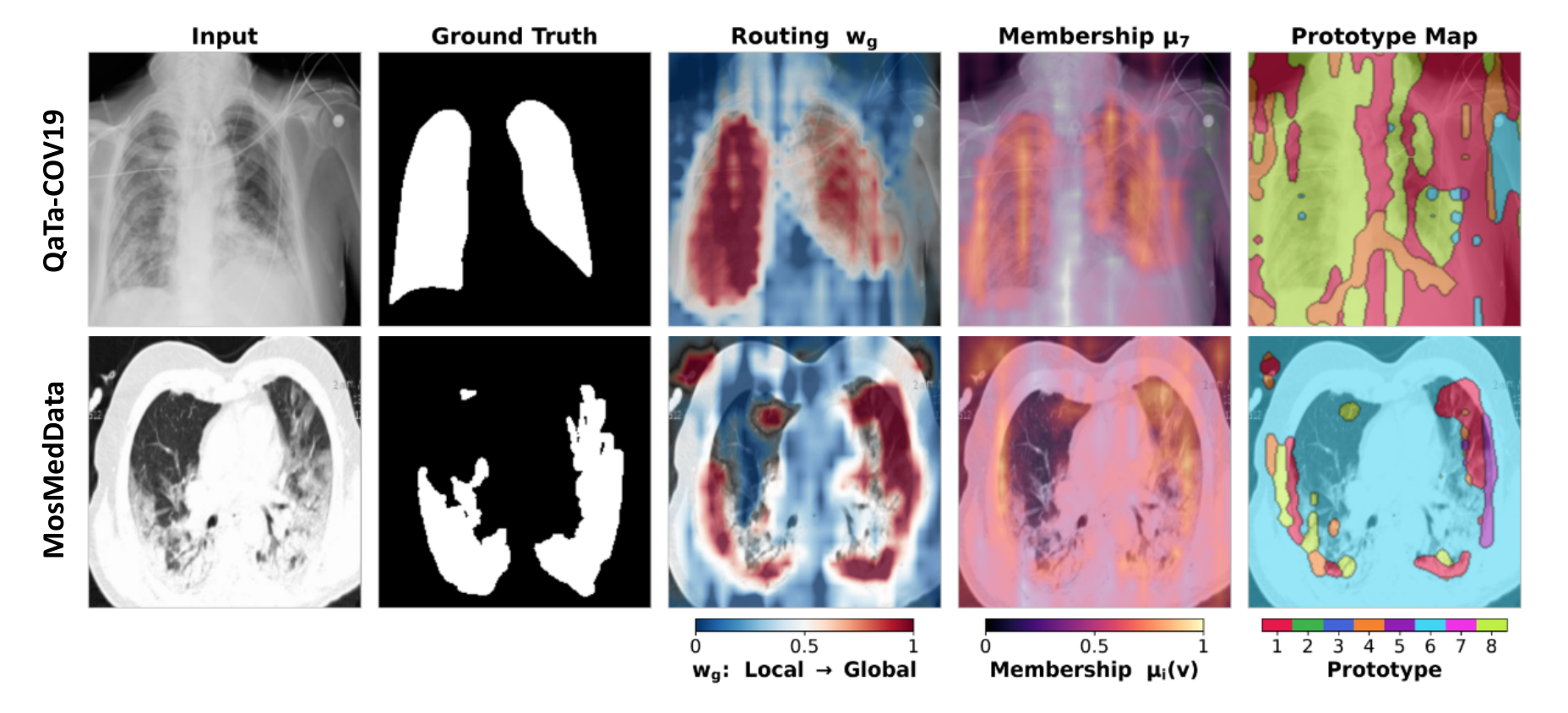}
    \caption{Qualitative visualization of the FRRA mechanism on (a) a QaTa-COV19 chest X-ray (top) and (b) a MosMedData axial CT slice (bottom). Each row shows, from left to right, the input,
    ground-truth mask, operator routing $w_g$ (blue: local convolution, red: global attention), dominant fuzzy-set membership $\mu_i(v)$, and the prototype map corresponding to the strongest of eight learned prototypes.}
    \label{fig:fuzzy_mechanism}
\end{figure*}

% ============================================================================
% STATISTICAL SIGNIFICANCE AND VARIABILITY
% ============================================================================
\section{Statistical Significance and Variability}
\label{sec:significance}

To assess the variability and statistical reliability of the reported segmentation results, all experiments are repeated using up to three independent random seeds. Table 1 from main manuscript reports the resulting mean $\pm$ standard deviation for Dice and mIoU achieved by MemberNet on QaTa-COV19, MosMedData++, and Kvasir-Seg. The standard deviations quantify the variation of MemberNet across runs, while the $\dagger$ marker denotes a statistically significant improvement of MemberNet over the next best method ($p<0.05$). MemberNet consistently attains the best Dice and mIoU across all three datasets, and the narrow standard deviations (below 0.3 in every case) confirm that its performance is stable from run to run. The accompanying significance markers further indicate that the gains delivered by MemberNet are statistically supported rather than arising solely from run-to-run variation.

% ============================================================================
% QUALITATIVE ANALYSIS
% ============================================================================
\section{Qualitative Analysis}
\label{sec:qualitative}

Figure~\ref{fig:fuzzy_mechanism} visualizes the internal behavior of FRRA on a QaTa-COV19 chest X-ray and a MosMedData axial CT slice. From left to right, the panels show the input, ground-truth mask, operator routing $w_g$, dominant fuzzy-set membership $\mu_i(v)$, and the strongest
assignment among eight learned prototypes. Together, these maps illustrate how spatial feature representations are converted into fuzzy memberships and subsequently into adaptive operator selection.

The \textbf{input} and \textbf{ground-truth} panels provide the visual context and corresponding target segmentation for each example. The \textbf{operator-routing map} $w_g$ visualizes the resulting allocation between the local convolution and global attention operators. Spatial
variation in $w_g$ indicates that FRRA does not apply the same processing path uniformly across the image: regions receiving stronger local convolution weights favor locally focused feature extraction, whereas regions with higher global-attention weights receive greater contextual
aggregation. Intermediate routing values represent a gradual combination of the two operators rather than a hard binary selection. 

The \textbf{dominant fuzzy-set membership} map $\mu_i(v)$ provides the intermediate fuzzy representation used to obtain this routing behavior. Each spatial location is associated with the fuzzy set receiving the strongest membership response, while the underlying membership values
remain continuous. Thus, neighboring or visually heterogeneous regions can exhibit different degrees of membership rather than being forced into a single discrete category. The spatial variation in these memberships provides the feature-dependent signal used by FRRA to modulate the
operator contributions.

The \textbf{prototype map} shows the strongest assignment among the eight learned fuzzy prototypes at each spatial location. It therefore indicates which learned feature-space representative is most strongly activated locally. Spatially coherent prototype assignments suggest that regions
with similar learned feature characteristics are grouped by the routing mechanism, while changes in prototype assignment indicate transitions between different feature patterns. These prototypes represent learned feature configurations rather than explicit anatomical or semantic
classes.

Across both the chest X-ray and CT examples, the routing, membership, and prototype maps exhibit spatially structured responses rather than uniform assignments. The qualitative results therefore illustrate the progression from spatial feature evidence, to fuzzy-set membership, to adaptive
allocation between local and global operators, providing an interpretable view of the FRRA routing mechanism across different imaging modalities.

% ============================================================================
% CALIBRATION ROBUSTNESS
% ============================================================================
\section{Calibration Robustness}
\label{sec:calibration}

To assess calibration robustness, we evaluate Expected Calibration Error (ECE) under progressively increasing Gaussian noise. Figure 6 from the main manuscript shows the calibration behavior of MemberNet as the noise level increases. MemberNet maintains a lower ECE and exhibits a smaller increase in
calibration error under stronger perturbations, indicating more stable confidence--accuracy alignment when the input is progressively degraded.

This result complements the qualitative FRRA visualization in Figure~\ref{fig:fuzzy_mechanism}. In Figure~\ref{fig:fuzzy_mechanism}, the membership and prototype maps show spatially varying feature assignments, while the corresponding routing map $w_g$ demonstrates how these assignments are translated into graded allocation between local convolution and global attention. Figure 6 (Main Manuscript) provides the corresponding model-level evaluation under input perturbation, showing that the model maintains more stable calibration as the visual evidence becomes noisier. Thus, the two figures provide complementary evidence: the qualitative visualization illustrates the feature-dependent fuzzy routing mechanism, whereas the ECE analysis demonstrates its association with improved calibration robustness under perturbation. These results support the role of fuzzy membership as a graded routing signal, without interpreting the membership values themselves as directly calibrated predictive uncertainty.

\begin{table}[t]
    \centering
    \caption{Comparison of computational efficiency between MemberNet and representative segmentation methods measured on an NVIDIA RTX A4000 GPU. \textbf{Bold}: best value in each column.}
    \label{tab:efficiency}
    \resizebox{\columnwidth}{!}{%
    \begin{tabular}{@{}l|c|c|c|c@{}}
        \toprule
        \textbf{Method} & \textbf{Params (M)} & \textbf{FLOPs (G)} &
        \textbf{Latency (ms)} & \textbf{FPS} \\
        \midrule
        \textbf{MemberNet} & 41.72 & \textbf{9.06} & \textbf{3.02} & \textbf{331.13} \\
        U-Net              & \textbf{14.80} & 50.30 & 16.77 & 59.64 \\
        UNet++             & 74.50 & 94.60 & 31.53 & 31.71 \\
        AttUNet            & 34.90 & 101.90 & 33.97 & 29.44 \\
        nnUNet              & 19.10 & 412.70 & 137.57 & 7.27 \\
        TransUNet           & 105.00 & 56.70 & 18.90 & 52.91 \\
        Swin-Unet           & 82.30 & 67.30 & 22.43 & 44.58 \\
        UCTransNet          & 65.60 & 63.20 & 21.07 & 47.47 \\
        Swin-UMamba         & 60.00 & 68.00 & 22.67 & 44.12 \\
        U-Mamba             & 18.51 & 375.78 & 125.26 & 7.98 \\
        MedSegDiff          & 25.00 & 1770.00 & 590.00 & 1.69 \\
        MedSegDiff-V2       & 46.00 & 983.00 & 327.67 & 3.05 \\
        \bottomrule
    \end{tabular}%
    }
\end{table}

%============================================================================
\section{Computational Efficiency}
\label{sec:efficiency}

We compare the computational cost of MemberNet with representative segmentation methods using the same input resolution ($224\times224$), batch size, hardware configuration, and implementation settings. Parameter counts and FLOPs are reported using a consistent accounting protocol across all methods, while latency and throughput are measured on an NVIDIA RTX A4000 GPU.

As shown in Table~\ref{tab:efficiency}, MemberNet requires only 9.06G FLOPs, the lowest computational cost among all compared methods, while using 41.72M parameters. It also achieves the lowest measured latency of 3.02~ms and the highest throughput of 331.13~FPS. Although its parameter count is higher than lightweight architectures such as U-Net (14.80M) and U-Mamba (18.51M), its substantially lower FLOP count demonstrates the low arithmetic complexity of the proposed architecture. In comparison, U-Net requires 50.30G FLOPs and 16.77~ms latency, while computationally heavier approaches such as nnUNet and MedSegDiff require 412.70G and 1770.00G FLOPs, respectively.

The results demonstrate that MemberNet achieves substantial computational savings while maintaining a competitive parameter footprint. Its low latency and high throughput further indicate that the proposed architecture is well suited for efficient inference. Overall, MemberNet provides a favorable accuracy--efficiency trade-off for text-guided medical image segmentation.

\FloatBarrier
% \end{document}

% \newpage
% \clearpage
% \input{V1/rebuttal}

\end{document}